\documentclass[10pt,twocolumn,letterpaper]{article}

\usepackage[pagenumbers]{cvpr}
\usepackage{algorithm}
\usepackage{algpseudocode}
\usepackage{multirow}
\usepackage{graphicx}

\renewenvironment{abstract}
  {\par\setlength{\parskip}{0pt}\centerline{\large\bfseries Abstract}
   \nobreak\vskip 6pt\noindent\itshape\ignorespaces}
  {\par}

\definecolor{cvprblue}{rgb}{0.21,0.49,0.74}
\usepackage[pagebackref,breaklinks,colorlinks,allcolors=cvprblue]{hyperref}

\title{Learning Solver-State Score Corrections for Hyperspectral Image Restoration}
\author{
  Yukun Cui$^{1}$\quad
  Jiangshe Zhang$^{1}$\thanks{Corresponding authors.}\quad
  Shuang Xu$^{2}$\quad
  Lilun Deng$^{1}$\quad
  Haowen Bai$^{3}$\\
  Tao Feng$^{4}$\quad
  Haotong Qin$^{5}$\quad
  Konrad Schindler$^{6}$\quad
  Zixiang Zhao$^{6}$\footnotemark[1]\\[1mm]
  \fontsize{10.95}{13}\selectfont
  $^{1}$Xi'an Jiaotong University\quad
  $^{2}$Northwestern Polytechnical University\quad
  $^{3}$Nanyang Technological University\\
  \fontsize{10.95}{13}\selectfont
  $^{4}$Tsinghua University\quad
  $^{5}$Hong Kong Polytechnic University\quad
  $^{6}$ETH Z\"urich\\[1mm]
  \texttt{cuiyukun@stu.xjtu.edu.cn; zixiang.zhao@ethz.ch}
}
\hypersetup{
  pdftitle={\thetitle},
  pdfauthor={Yukun Cui, Jiangshe Zhang, Shuang Xu, Lilun Deng, Haowen Bai, Tao Feng, Haotong Qin, Konrad Schindler, Zixiang Zhao}
}

\begin{document}
\maketitle
\begin{abstract}
Hyperspectral image restoration aims to suppress noise or enhance spatial resolution while preserving spectral information.
Model-based methods formulate restoration as an optimization problem that combines data fidelity with priors such as low rank and local smoothness.
Specifically, these priors encode common structures across scenes, leaving scene-specific prior modeling a challenge.
However, solving these optimization problems iteratively produces intermediate estimates that reflect the observed scene, offering an opportunity to learn scene-specific statistical corrections that complement the generic priors.
To this end, we propose a self-supervised score-correction framework within the alternating direction method of multipliers (ADMM).
Starting from the optimal state-regression predictor, we derive an additive score correction to the proximal input while retaining the original structural regularization.
Two correction branches learn this update at test time without clean training targets.
The Coarse Correction Branch approximates the score correction from uncorrected ADMM states.
However, applying this correction can shift the distribution of subsequent proximal inputs away from the training distribution.
Therefore, the Residual Correction Branch learns the remaining correction from states generated with the coarse branch.
During reconstruction, both branches process the same proximal input, and their corrections are added before the proximal update.
Our theoretical analysis further establishes sufficient conditions for bounded ADMM trajectory deviations under changes in correction outputs.
Experiments on unguided hyperspectral denoising and panchromatic-guided joint denoising and super-resolution demonstrate competitive performance.
\end{abstract}

\section{Introduction}
\label{sec:introduction}

\begin{figure}[t]
    \centering
    \includegraphics[width=\columnwidth]{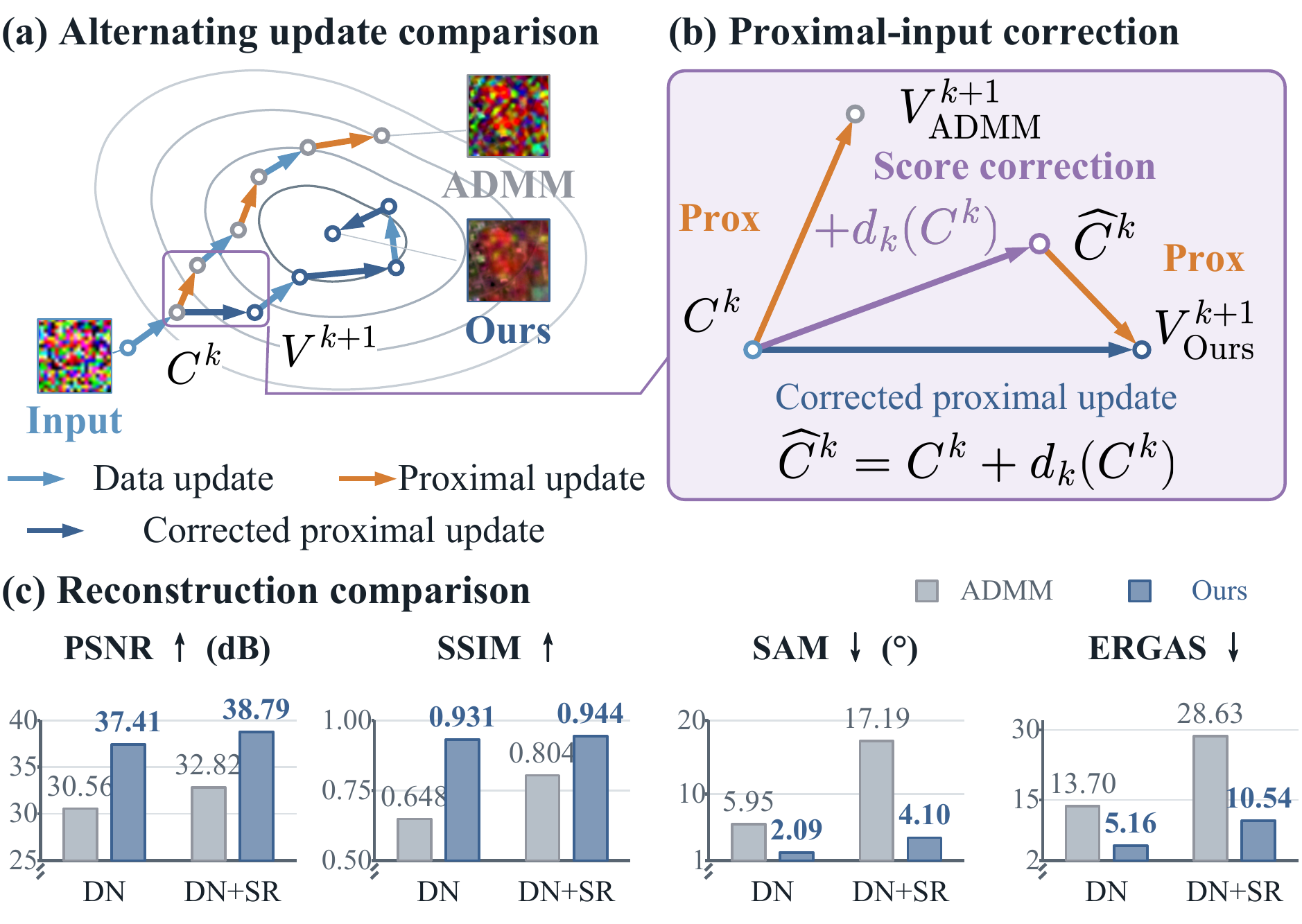}
    \caption{Overview of solver-state score correction.
    (a) Schematic comparison of alternating updates.
    {(b) Score correction before the proximal update.}
    (c) Reconstruction comparison against ADMM with matched parameters.
    DN denotes unguided HSI denoising; DN+SR denotes PAN-guided
    joint denoising and super-resolution.}
    \label{fig:motivation}
\end{figure}

Hyperspectral images play an important role in remote sensing, supporting land-cover classification~\cite{hsi_qsspn}, target detection~\cite{hsi_specdetr}, and change detection~\cite{hsi_hyperfree}.
They capture spatial structure and spectral information across many narrow, contiguous bands.
However, sensor noise degrades the measurements, and the limited light collected in each band makes it difficult to achieve both high spatial resolution and a high signal-to-noise ratio~\cite{hsi_noise_review,hsi_pan_review}.
Therefore, noise contamination and limited spatial resolution are two common degradations in hyperspectral imaging.
When only a noisy hyperspectral image (HSI) is available, denoising can exploit its internal spatial--spectral correlations~\cite{hsi_noise_review}.
With an additional high-resolution panchromatic image (PAN), restoration can use its spatial details for joint denoising and super-resolution~\cite{hipandas}.

These restoration problems are commonly addressed through data-driven learning or model-based optimization.
Data-driven methods learn restoration mappings or image priors from training data~\cite{hsdt,hirdiff}.
Model-based methods provide a direct way to reconstruct an image from its observations by combining a degradation model with structural priors.
The resulting objective balances agreement with the measurements against constraints such as spectral low rank, nonlocal self-similarity, and spatial smoothness~\cite{lrtdtv,ngmeet,rctv}.
To solve this objective, the alternating direction method of multipliers (ADMM) alternates between data-fidelity and regularization subproblems, with dual updates promoting consistency between the split variables~\cite{boyd_admm}.
However, these priors encode structures shared across scenes and may not fully capture the spatial--spectral statistics of a particular scene~\cite{hirdiff}.

To complement these generic priors, several methods incorporate representations learned from the observations into optimization-based restoration~\cite{dip,gdd,cfinr,hipandas,zshr}.
Diffusion-based methods also use learned image statistics: HIR-Diff~\cite{hirdiff} combines a pretrained diffusion prior with data-fidelity and total-variation guidance, while DM-ZS~\cite{dmzs} introduces iterative zero-shot guidance for hyperspectral pansharpening.
The denoising training of Gaussian diffusion models is closely related to score matching, which estimates the gradient of the perturbed distribution's log density and provides a statistical direction for denoising~\cite{dsm,hirdiff}.
Such score estimates can be learned through regression on samples and their perturbed versions~\cite{noise2score,c2s}.
In ADMM, iterative data and regularization updates generate intermediate estimates that reflect the observed scene.
The connection between denoising regression and score estimation offers a way to learn scene-specific score corrections from these states, complementing the generic priors with learned statistical information.

Motivated by this insight, we propose a self-supervised score-correction framework for hyperspectral restoration based on intermediate ADMM states, as illustrated in Fig.~\ref{fig:motivation}(a).
We first derive the score-correction form of the optimal predictor for self-supervised state regression and incorporate it into ADMM.
The correction acts on the proximal input, which combines the current data update with dual feedback.
By shifting the center of the regularization subproblem, it allows the learned statistical direction and the original structural constraints to jointly determine the update shown in Fig.~\ref{fig:motivation}(b).
To approximate this correction, we introduce a Coarse Correction Branch trained through self-supervised regression on intermediate ADMM states without clean reference images.
However, applying this branch changes subsequent proximal inputs, potentially shifting their distribution away from the training distribution.
We therefore introduce a Residual Correction Branch that learns the remaining correction on states generated with the frozen coarse branch.
Trajectory feedback further adapts this branch using states generated by both branches.
During reconstruction, both branches process the same proximal input, and their corrections are added before the proximal update.
Our theoretical analysis establishes sufficient conditions under which ADMM trajectory deviations remain bounded as correction outputs vary.
On both tasks, our method outperforms ADMM with matched solver parameters (Fig.~\ref{fig:motivation}(c)) and existing methods under different degradations.
Our main contributions are as follows:
\begin{itemize}
    \item \textbf{Solver-state score correction.}
    We derive score correction for ADMM proximal inputs through self-supervised regression.
    Under the stated assumptions, the optimal prediction equals the conditional mean of the ideal state.

    \item \textbf{Two-branch correction learning.}
    Two branches approximate this correction while adapting to input distribution shift.
    The Coarse Correction Branch learns from ADMM states, while the Residual Correction Branch learns the remaining correction with trajectory feedback.

    \item \textbf{Stability-guided network design.}
    We establish sufficient conditions for bounded ADMM trajectory deviations under varying corrections.
    This result motivates a network design with bounded correction outputs.
\end{itemize}

\section{Related Work}
\label{sec:related_work}

\subsection{Priors for Hyperspectral Restoration}
\label{sec:rw_hyperspectral}

Hyperspectral restoration uses explicit structural priors and learned image representations to constrain reconstruction from degraded observations.
LRTDTV combines low-rank tensors with total variation (TV)~\cite{lrtdtv}, NGmeet couples nonlocal similarity with spectral low-rank representations~\cite{ngmeet}, and RCTV regularizes representative coefficients with TV~\cite{rctv}.
With PAN guidance, PWRCTV weights coefficient-domain regularization using PAN gradients~\cite{pwrctv}.
Neural architectures also provide implicit priors: DIP, Deep Decoder, and Guided Deep Decoder fit networks to the observations under architectural or guidance constraints~\cite{dip,deepdecoder,gdd}.
For HSI restoration, CF-INR embeds a cross-frequency tensor implicit representation with adaptive rank and frequency parameters in ADMM~\cite{cfinr}.
For pansharpening, $\rho$-PNN adapts a fusion network to the observed images~\cite{rhopnn}.
For joint denoising and super-resolution, UHipandas combines guided denoising, guided super-resolution, and PAN reconstruction~\cite{hipandas}, whereas ZSHR learns a reflectance--illumination decomposition under PAN constraints~\cite{zshr}.
Diffusion models provide probabilistic priors for iterative restoration.
DDS2M optimizes spatial and spectral networks during reverse diffusion to construct variational sampling transitions from degraded observations~\cite{dds2m}.
HIR-Diff guides pretrained diffusion sampling using gradients of a data-fidelity and TV objective~\cite{hirdiff}.
For pansharpening, PLRDiff combines a low-rank representation with a diffusion prior~\cite{plrdiff}, while DM-ZS introduces iterative zero-shot guidance~\cite{dmzs}.

\subsection{Self-Supervised Score Learning}
\label{sec:rw_observation_learning}

Self-supervised score learning uses corrupted observations and known perturbations to construct training objectives without clean reference images.
Denoising score matching connects denoising regression under Gaussian perturbations to the score of the perturbed data distribution~\cite{dsm}.
Building on this connection, Noise2Score estimates noisy-image scores and uses Tweedie's formula for denoising under an assumed noise model~\cite{noise2score}.
C2S extends denoising score matching to noisy observations, learning denoising predictors from further-corrupted inputs~\cite{c2s}.
Related approaches learn diffusion priors directly from corrupted measurements.
GSURE-based training constructs a risk-estimation objective~\cite{gsure}, Ambient Diffusion introduces additional measurement corruption~\cite{ambient}, and expectation-maximization approaches alternate posterior sampling with prior learning~\cite{em}.
Our method applies score-based regression to intermediate ADMM states, learning additive corrections to proximal inputs while retaining the original regularization.

\makeatletter
\@ifundefined{theorem}{\newtheorem{theorem}{Theorem}}{}
\makeatother

\section{Method}
\label{sec:method}

In this section, we introduce the proposed self-supervised score-correction framework.
Section~\ref{sec:method_score_correction} derives a score-based estimator and incorporates its learned correction into ADMM.
Section~\ref{sec:method_trajectory_learning} presents two-branch learning with trajectory feedback.
Section~\ref{sec:method_feedback_analysis} establishes sufficient conditions for bounded ADMM trajectory deviations.

\subsection{Score Correction in ADMM}
\label{sec:method_score_correction}
This subsection presents a unified ADMM formulation for different remote sensing image restoration tasks. Based on this formulation, we derive the optimal score correction.
\paragraph{Unified degradation model and ADMM.}
Let $X$ denote the HSI to be restored, $Y$ the observed noisy HSI, and $P$ the high-resolution panchromatic (PAN) image. Our goal is to recover $X$ from $Y$, using $P$ as additional spatial guidance in PAN-guided restoration. We exploit the spectral low-rank structure by writing $X=EB$. Here, $E$ is a spectral basis estimated from the observations and then fixed, and $B$ contains the coefficient maps. And $X\in\mathbb R^{d\times n}$, $E\in\mathbb R^{d\times r}$, and $B\in\mathbb R^{r\times n}$, where $d$, $n$, and $r\ll d$ denote the band count, target pixel count, and subspace dimension, respectively. Unguided HSI denoising and PAN-guided joint denoising and super-resolution share the degradation model
\begin{equation}
y=\mathcal D(X)+N,\qquad X=EB,
\label{eq:method_degradation}
\end{equation}
where $y$ denotes the observations, $\mathcal D$ is the degradation operator, and $N$ denotes observation noise. For unguided denoising, $Y$ has the target spatial resolution, $y=Y$, and $\mathcal D=I$. For PAN-guided joint restoration, $Y$ is a low-resolution HSI, $y=(Y,P)$, and $\mathcal D(X)=(\mathcal H(X),\mathcal R(X))$, where $\mathcal H$ denotes spatial blurring and downsampling and $\mathcal R$ the PAN spectral response.

We reconstruct $B$ by solving
\begin{equation}
\min_B f(B)+\lambda\Psi(B),\quad
f(B)=\tfrac12\|\mathcal D(EB)-y\|^2.
\label{eq:method_objective}
\end{equation}
Here, $\Psi$ is a spatial--spectral regularizer, and $\lambda>0$ controls its strength.
By introducing an auxiliary variable $V$ with constraint $B=V$ and a scaled dual variable $U$, ADMM solves Eq.~\eqref{eq:method_objective} through
\begin{equation}
\begin{aligned}
B^{k+1}&=\arg\min_B\bigl\{f(B)+\tfrac\rho2\|B-V^k+U^k\|_F^2\bigr\},\\
C^k&=B^{k+1}+U^k,\\
V^{k+1}&=\operatorname{prox}_{(\lambda/\rho)\Psi}(C^k),\\
U^{k+1}&=U^k+B^{k+1}-V^{k+1},
\end{aligned}
\label{eq:method_admm}
\end{equation}
where $\rho>0$ is the penalty parameter. We refer to the intermediate ADMM state $C^k$ entering the proximal update as the proximal input. The proximal operator is defined as
\begin{equation*}
\operatorname{prox}_{(\lambda/\rho)\Psi}(C)
=\arg\min_V\bigl\{\tfrac{\lambda}{\rho}\Psi(V)
+\tfrac12\|V-C\|_F^2\bigr\}.
\end{equation*}

\paragraph{Optimal score correction.}
Let $C$ denote a proximal input in Eq.~\eqref{eq:method_admm}.
For both restoration tasks, the conditioning information $h$ includes the ADMM iteration index $k$; the guided task additionally includes the PAN image.
We perturb $C$ with Gaussian noise of standard deviation $\sigma>0$:
\begin{equation}
C_\sigma=C+\sigma\epsilon,\qquad \epsilon\sim\mathcal N(0,I),
\label{eq:method_perturbation}
\end{equation}
where $\epsilon$ is independent of $(C,h)$.
Let $p_\sigma(c\mid h)$ be the conditional density of $C_\sigma$ and $s_\sigma(c\mid h)=\nabla_c\log p_\sigma(c\mid h)$ its score, where $c$ is a value of $C_\sigma$.
The following theorem shows how score correction estimates an ideal proximal-input state.

\begin{theorem}
\label{thm:method_score_regression}
Assume $\mathbb E\|C\|^2<\infty$. We have
\begin{equation}
\mathbb E[C\mid C_\sigma=c,h]
=c+\sigma^2s_\sigma(c\mid h).
\label{eq:method_score_identity}
\end{equation}
Additionally, suppose $C=C_\star+\sigma_0\epsilon_0$, where $C_\star$ is an ideal proximal-input state and $\sigma_0>0$ is the residual noise standard deviation.
Given $h$, $C_\star$, $\epsilon_0$, and $\epsilon$ are mutually independent, with $\epsilon_0\sim\mathcal N(0,I)$.
Set $\kappa_\sigma=\sigma_0^2+\sigma^2$ and define $\widehat C^*(c,h)=c+\kappa_\sigma s_\sigma(c\mid h)$. Let $C_h=(C_\sigma,h)$ denote the pair consisting of the perturbed proximal input and its conditioning information. Then
\begin{equation}
\widehat C^*(C_h)
=\mathbb E[C_\star\mid C_h].
\label{eq:method_latent_reference}
\end{equation}
\end{theorem}

\begin{figure*}[t]
    \centering
    \includegraphics[width=0.95\textwidth]
    {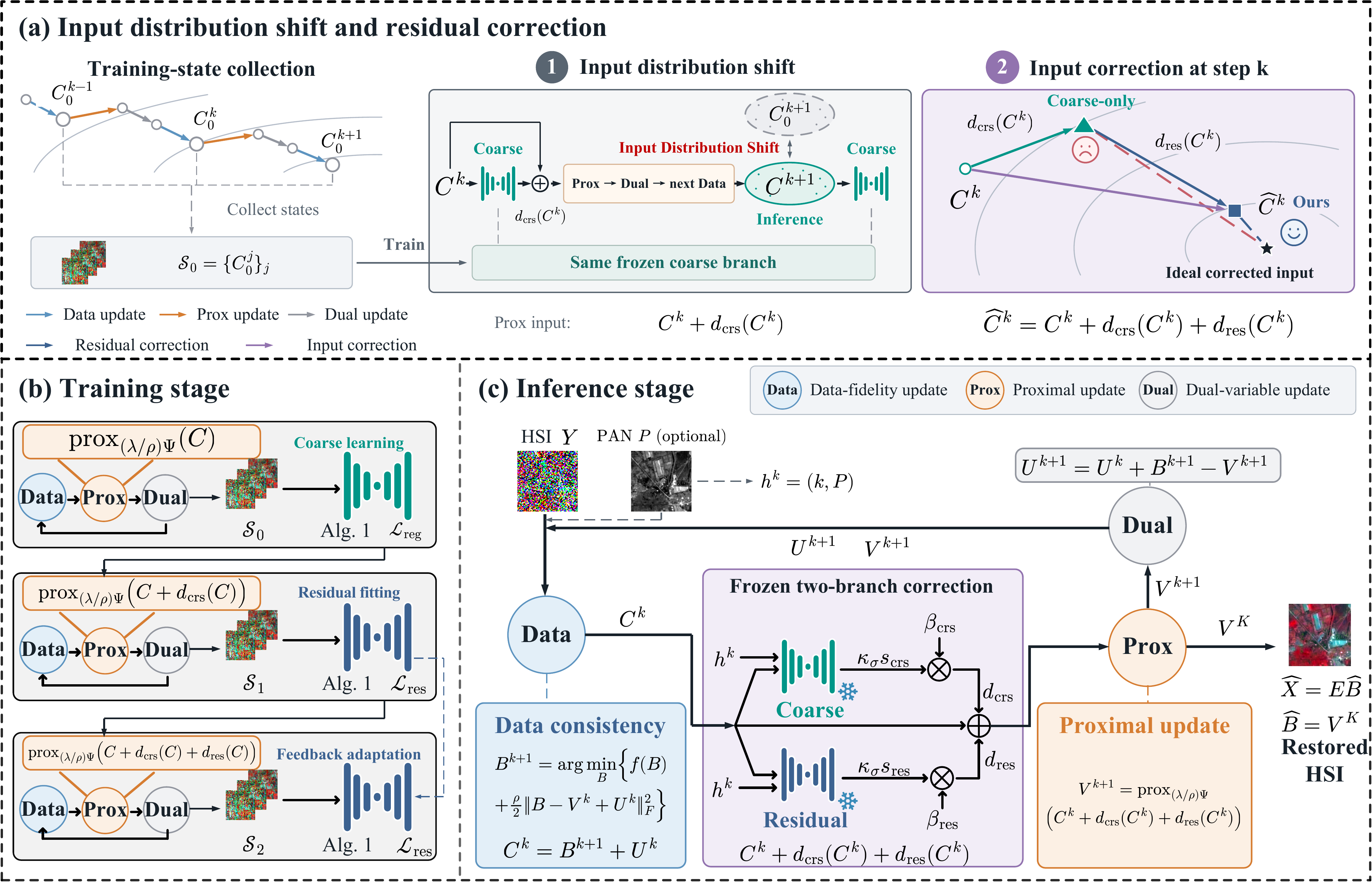}
    \caption{Overview of the proposed framework.
    (a) Conceptual illustration of correction-induced input distribution shift and residual correction.
    (b) Three-stage self-supervised training: coarse learning, residual fitting, and feedback adaptation.
    The coarse branch is frozen after the first stage; feedback adaptation continues training the same residual branch on states generated by both branches.
    (c) Both frozen branches process the same proximal input and conditioning information, and their bounded corrections are added before the proximal update.
    PAN guidance and the additional PAN consistency loss are used only for joint restoration.}
    \label{fig:framework}
\end{figure*}

Theorem~\ref{thm:method_score_regression} expresses the conditional mean of the ideal state $C_\star$ as the perturbed input $C_\sigma$ plus a score correction.
To approximate this conditional mean, we seek a predictor $\widehat C$ by minimizing $\mathbb E\|\widehat C-\widehat C^*\|^2$.
With both predictors evaluated at $(C_h)$, substitution of Eq.~\eqref{eq:method_score_identity} gives
\begingroup
\begin{equation*}
\begin{aligned}
&\mathbb E\|\widehat C-\widehat C^*\|^2\\
&=\mathbb E\bigl\|\widehat C-C_\sigma
-\kappa_\sigma s_\sigma(C_\sigma\mid h)\bigr\|^2\\
&=\mathbb E\bigl\|\widehat C-C_\sigma
-\tfrac{\kappa_\sigma}{\sigma^2}
\bigl(\mathbb E[C\mid C_h]-C_\sigma\bigr)\bigr\|^2\\
&=\bigl(\tfrac{\kappa_\sigma}{\sigma^2}\bigr)^2
\mathbb E\bigl\|\tfrac{\sigma^2}{\kappa_\sigma}\widehat C
+(1-\tfrac{\sigma^2}{\kappa_\sigma})C_\sigma
-\mathbb E[C\mid C_h]\bigr\|^2\\
&=\bigl(\tfrac{\kappa_\sigma}{\sigma^2}\bigr)^2
\mathbb E\bigl\|\tfrac{\sigma^2}{\kappa_\sigma}\widehat C
+(1-\tfrac{\sigma^2}{\kappa_\sigma})C_\sigma-C\bigr\|^2\\
&\quad-\bigl(\tfrac{\kappa_\sigma}{\sigma^2}\bigr)^2
\mathbb E\|C-\mathbb E[C\mid C_h]\|^2.
\end{aligned}
\end{equation*}
\endgroup
The cross term vanishes in expectation, and the subtracted term is independent of the predictor, so it does not affect the minimizer.
Thus, minimizing the ideal prediction error is equivalent to minimizing
\begingroup
\begin{equation}
\mathcal L_{\mathrm{reg}}(\widehat C)
=\mathbb E\bigl\|\tfrac{\sigma^2}{\kappa_\sigma}\widehat C(C_h)
+(1-\tfrac{\sigma^2}{\kappa_\sigma})C_\sigma-C\bigr\|^2.
\label{eq:method_score_loss}
\end{equation}
\endgroup

To approximate the estimator in Theorem~\ref{thm:method_score_regression}, we parameterize the score by $s_\theta(c,h)$ and train the corresponding predictor $\widehat C(c,h;\theta)=c+\kappa_\sigma s_\theta(c,h)$ using Eq.~\eqref{eq:method_score_loss}.
At iteration $k$, this gives the correction
\begin{equation}
d_k(C^k)=\beta_k\kappa_\sigma s_\theta(C^k,h^k),
\label{eq:method_energy_step}
\end{equation}
where $\beta_k\ge0$ controls its strength and $h^k$ contains the current conditioning information.
We insert this correction into the proximal update:
\begin{equation}
\operatorname{prox}_{(\lambda/\rho)\Psi}\bigl(C^k+d_k(C^k)\bigr).
\label{eq:method_corrected_prior}
\end{equation}
This correction shifts the center of the regularization subproblem, while the proximal operator retains the original structural regularization.
Section~\ref{sec:method_trajectory_learning} presents the training of the two correction branches.

\subsection{Self-Supervised Correction Learning}
\label{sec:method_trajectory_learning}

This subsection describes how neural networks approximate the ideal score correction.
The proximal inputs generated by ADMM in Eq.~\eqref{eq:method_admm} provide self-supervised training samples.
However, as illustrated in Fig.~\ref{fig:framework}(a), inserting a learned correction into ADMM may shift the distribution of subsequent proximal inputs away from the training distribution.
We therefore introduce a Coarse Correction Branch and a Residual Correction Branch.
As shown in Fig.~\ref{fig:framework}(b), training proceeds through coarse learning, residual fitting, and feedback adaptation, with the coarse branch frozen during the latter two stages.

\paragraph{Coarse Correction Branch.}
This branch learns a coarse correction  from the proximal inputs generated by Eq.~\eqref{eq:method_admm}, which form $\mathcal S_0=\{C_0^k\}_k$.
Its predictor is $\widehat C_{\mathrm{crs}}(C_\sigma,h;\theta_{\mathrm{crs}})$.
Using Algorithm~\ref{alg:method_score_training} on $\mathcal S_0$, we obtain $\theta_{\mathrm{crs}}$ with $\mathcal L=\mathcal L_{\mathrm{reg}}$ defined in Eq.~\eqref{eq:method_score_loss}.
The trained parameters $\theta_{\mathrm{crs}}$ are then frozen, and the predictor provides the coarse correction $d_{\mathrm{crs}}$ through Eq.~\eqref{eq:method_energy_step}.

\begin{algorithm}[t]
\caption{Self-Supervised Score Correction Training}
\label{alg:method_score_training}
\small
\raggedright
\algrenewcommand{\algorithmicindent}{0.9em}
\algrenewcommand{\algorithmicrequire}{\textbf{Input:}}
\algrenewcommand{\algorithmicensure}{\textbf{Output:}}
\algrenewcommand{\algorithmiccomment}[1]{\hfill{\footnotesize$\triangleright$~#1}}
\begin{algorithmic}[1]
\Require State set $\mathcal S$, observations $y$, predictor $\widehat C(\cdot;\theta)$ with current parameters $\theta$, training objective $\mathcal L$ and 
$0<\sigma_0^2<\kappa_{\min}<\kappa_{\max}$.
\Ensure Updated parameters $\theta$
\For{each training step}
    \State Sample $C\in\mathcal S$ with $h$
    \State $\kappa_\sigma\sim\operatorname{LogUniform}(\kappa_{\min},\kappa_{\max})$
    \State $\epsilon\sim\mathcal N(0,I)$
    \State $\sigma\gets\sqrt{\kappa_\sigma-\sigma_0^2}$,\quad $C_\sigma\gets C+\sigma\epsilon$
    \State $\widehat C\gets\widehat C(C_\sigma,h;\theta)$
    \State $\ell\gets$  $\mathcal L(\widehat C)$
    \State $\theta\gets\operatorname{AdamW}(\theta,\nabla_\theta\ell)$
\EndFor
\State \Return $\theta$
\end{algorithmic}
\end{algorithm}

\paragraph{Residual Correction Branch.}
This branch addresses input distribution shift through two training stages: residual fitting and feedback adaptation.
Residual fitting learns the remaining correction on states generated with the frozen Coarse Correction Branch.
Because the residual branch can itself induce input distribution shift, feedback adaptation continues training it on states generated by both branches.

In the residual fitting stage, the frozen coarse correction $d_{\mathrm{crs}}$ modifies the proximal update:
\begin{equation}
\begin{aligned}
&\operatorname{prox}_{(\lambda/\rho)\Psi}\bigl(C+d_{\mathrm{crs}}(C)\bigr)\\
&\quad=\arg\min_B\Bigl\{\tfrac\lambda\rho\Psi(B)
+\tfrac12\|B-C-d_{\mathrm{crs}}(C)\|^2\Bigr\}.
\end{aligned}
\label{eq:method_base_corrected_prior}
\end{equation}
Running ADMM in Eq.~\eqref{eq:method_admm} with this update yields the proximal-input set \(\mathcal S_1=\{C^k_1\}_k\).
We fit the residual branch's predictor $\widehat C_{\mathrm{res}}(C_\sigma,h;\theta_{\mathrm{res}})$ on these states.
Let $\widehat C^*$ be the optimal predictor from Section~\ref{sec:method_score_correction} for the current state distribution.
All predictions below are evaluated at the same input $(C_\sigma,h)$.
The frozen coarse branch already contributes to the correction, so the residual branch learns the remaining increment.
With correction strengths $\beta_{\mathrm{crs}}\ge0$ and $\beta_{\mathrm{res}}>0$, we aim to approximate the ideal increment with gain $\beta_{\mathrm{res}}$:
\begin{equation*}
\begin{aligned}
\beta_{\mathrm{crs}}(\widehat C_{\mathrm{crs}}-C_\sigma)
+\beta_{\mathrm{res}}(\widehat C_{\mathrm{res}}-C_\sigma)
\approx
\beta_{\mathrm{res}}(\widehat C^*-C_\sigma).
\end{aligned}
\end{equation*}
Subtracting the frozen coarse contribution and dividing
by $\beta_{\mathrm{res}}$ gives the residual target,
leading to the following fitting objective:
\begin{equation*}
\begin{aligned}
&\mathbb E\Bigl\|
\widehat C_{\mathrm{res}}-
\Bigl[\widehat C^*
-\tfrac{\beta_{\mathrm{crs}}}{\beta_{\mathrm{res}}}
(\widehat C_{\mathrm{crs}}-C_\sigma)\Bigr]
\Bigr\|^2\\
&=\mathbb E\Bigl\|
\Bigl[\widehat C_{\mathrm{res}}+
\tfrac{\beta_{\mathrm{crs}}}{\beta_{\mathrm{res}}}
(\widehat C_{\mathrm{crs}}-C_\sigma)\Bigr]
-\widehat C^*
\Bigr\|^2.
\end{aligned}
\end{equation*}
Applying the regression equivalence in Section~\ref{sec:method_score_correction} to this combined predictor yields the self-supervised residual loss:
\begin{equation}
\begin{aligned}
\mathcal L_{\mathrm{res}}(\widehat C_{\mathrm{res}})
&=\mathbb E\Bigl\|\tfrac{\sigma^2}{\kappa_\sigma}
\Bigl[\widehat C_{\mathrm{res}}+\tfrac{\beta_{\mathrm{crs}}}{\beta_{\mathrm{res}}}
(\widehat C_{\mathrm{crs}}-C_\sigma)\Bigr]\\
&\qquad+\bigl(1-\tfrac{\sigma^2}{\kappa_\sigma}\bigr)C_\sigma-C\Bigr\|^2.
\end{aligned}
\label{eq:method_residual_training}
\end{equation}
With $\theta_{\mathrm{crs}}$ frozen, Algorithm~\ref{alg:method_score_training} learns $\theta_{\mathrm{res}}$ from initialization on $\mathcal S_1$ with $\mathcal L=\mathcal L_{\mathrm{res}}$ defined in Eq.~\eqref{eq:method_residual_training}.
The resulting predictor provides the residual correction $d_{\mathrm{res}}$ through Eq.~\eqref{eq:method_energy_step}.

In the feedback adaptation stage, we hold both branches fixed to generate a new ADMM trajectory using
\begingroup
\begin{equation}
\begin{aligned}
&\operatorname{prox}_{(\lambda/\rho)\Psi}
\bigl(C+d_{\mathrm{crs}}(C)+d_{\mathrm{res}}(C)\bigr)\\
&=\arg\min_B\Bigl\{\tfrac\lambda\rho\Psi(B)
+\tfrac12\|B-C-d_{\mathrm{crs}}(C)-d_{\mathrm{res}}(C)\|^2\Bigr\}.
\end{aligned}
\label{eq:method_feedback_prior}
\end{equation}
\endgroup
The proximal inputs generated by this ADMM trajectory form the updated state set $\mathcal S_2=\{C_2^k\}_k$.
On this fixed set, Algorithm~\ref{alg:method_score_training} continues updating $\theta_{\mathrm{res}}$ from the residual fitting stage using $\mathcal L_{\mathrm{res}}$, while keeping $\theta_{\mathrm{crs}}$ frozen.
After feedback adaptation, both branches are frozen for reconstruction.
As shown in Fig.~\ref{fig:framework}(c), they process the same proximal input, and their corrections are summed before the proximal update in Eq.~\eqref{eq:method_feedback_prior}.
For PAN-guided restoration, each stage additionally uses a PAN consistency loss $\mathcal L_{\mathrm{obs}}$ with weight $\lambda_{\mathrm{obs}}$.
This loss compares $\mathcal R(\widehat X)$ with the observed PAN image $P$, where $\widehat X$ is the HSI estimate obtained with the learned correction.

\subsection{Correction Design for Stability}
\label{sec:method_feedback_analysis}

The preceding subsections derive an ideal score correction and learn its approximation with two branches.
In practice, finite network capacity and training limitations introduce approximation errors, while input distribution shift can further affect the predictions.
We therefore examine conditions on the correction outputs and the ADMM updates that keep the resulting trajectory deviations bounded, and use these conditions to guide the design of bounded network outputs.

We consider ADMM in Eq.~\eqref{eq:method_admm}, with the proximal step replaced by the two-branch update in Eq.~\eqref{eq:method_feedback_prior}.
Here, the correction output is the combined increment from both branches that is added to the proximal input.
We compare two ADMM runs with the same observations, initialization, and solver settings, but potentially different correction outputs.
Each run uses a fixed pair of correction networks, with proximal inputs denoted by $C^k$ and $\widetilde C^k$, respectively.
Let $C_{\mathrm{aux}}^{k+1}$ be the proximal input obtained by taking one complete ADMM step from the state associated with $\widetilde C^k$, using the correction networks of the first trajectory.
At the common input $\widetilde C^k$, let $\Delta^k$ and $\widetilde\Delta^k$ denote the combined corrections from the first and second runs, respectively.
These increments yield $C_{\mathrm{aux}}^{k+1}$ and $\widetilde C^{k+1}$ through the same ADMM update.

\begin{theorem}
\label{thm:method_feedback_stability}
Assume that the following conditions hold for all proximal inputs under consideration and at every iteration.
The combined corrections satisfy
$\max\{\|\Delta^k\|,\|\widetilde\Delta^k\|\}\le M$.
Under the same correction networks, the complete ADMM update satisfies
$\|C^{k+1}-C_{\mathrm{aux}}^{k+1}\|
\le\gamma\|C^k-\widetilde C^k\|$.
For different correction outputs at the same input, it satisfies
$\|C_{\mathrm{aux}}^{k+1}-\widetilde C^{k+1}\|
\le a\|\Delta^k-\widetilde\Delta^k\|$.
Here, $M\ge0$, $0<\gamma<1$, and $a\ge0$ are independent of the inputs and iteration index.
If $C^0=\widetilde C^0$, then
\begin{equation}
\label{eq:method_feedback_bound}
\|C^k-\widetilde C^k\|
\le 2aM\frac{1-\gamma^k}{1-\gamma}
\le\frac{2aM}{1-\gamma}.
\end{equation}
\end{theorem}

Under these conditions, ADMM reduces existing state differences, while each new difference introduced by the correction outputs is also bounded.
The effects of these correction differences therefore do not grow without bound over successive iterations.
To satisfy the output-bound condition in
Theorem~\ref{thm:method_feedback_stability},
we apply a scaled hyperbolic tangent ($\tanh$) function
to the correction output of each branch.
With fixed, bounded output scales and correction gains, their combined increment has a uniform norm bound $M$.
When the complete ADMM update also satisfies the contraction and sensitivity conditions above, the trajectory deviation caused by different correction outputs remains bounded.

\section{Experiments}
\label{sec:experiments}

\begin{table*}[t]
\centering
\caption{Quantitative results on Dongying (best in bold, second best underlined).}
\label{tab:exp-hipandas}
\label{tab:exp-hipandas-gaussian}
\label{tab:exp-hipandas-mixed}
\footnotesize
\setlength{\tabcolsep}{1.8pt}
\renewcommand{\arraystretch}{0.98}
\setlength{\aboverulesep}{1pt}
\setlength{\belowrulesep}{1.5pt}
\setlength{\cmidrulesep}{1pt}
\begin{tabular*}{\textwidth}{@{\extracolsep{\fill}}*{13}{c}@{}}
\toprule
 & \multicolumn{4}{c}{i.i.d. Gaussian ($\sigma=10$)} & \multicolumn{4}{c}{i.i.d. Gaussian ($\sigma=30$)} & \multicolumn{4}{c}{non-i.i.d. Gaussian ($\sigma\in[10,50]$)} \\
\cmidrule(lr){2-5}\cmidrule(lr){6-9}\cmidrule(lr){10-13}
Methods & PSNR $\uparrow$ & SSIM $\uparrow$ & ERGAS $\downarrow$ & SAM $\downarrow$ & PSNR $\uparrow$ & SSIM $\uparrow$ & ERGAS $\downarrow$ & SAM $\downarrow$ & PSNR $\uparrow$ & SSIM $\uparrow$ & ERGAS $\downarrow$ & SAM $\downarrow$ \\
\midrule
PLRDiff + HIR-Diff & 34.52 & 0.8215 & 16.49 & 6.73 & 32.20 & 0.8115 & 20.36 & 8.96 & 31.01 & 0.7670 & 23.66 & 12.73 \\
PLRDiff + PWRCTV & 38.10 & 0.9445 & 12.22 & 5.42 & 33.43 & 0.9156 & 18.93 & 9.02 & 32.73 & 0.9082 & 21.31 & 12.05 \\
SwinIR + HIR-Diff & 33.88 & 0.8512 & 22.02 & 4.69 & 27.79 & 0.4978 & 33.18 & 10.21 & 27.18 & 0.4962 & 35.11 & 12.66 \\
SwinIR + PWRCTV & 31.66 & 0.7815 & 65.58 & 8.33 & 21.16 & 0.3662 & 422.81 & 29.96 & 22.62 & 0.4464 & 489.23 & 31.18 \\
R-PNN + HIR-Diff & 33.80 & 0.8068 & 17.49 & 6.22 & 29.10 & 0.6743 & 25.03 & 9.28 & 29.59 & 0.6866 & 25.12 & 10.90 \\
R-PNN + PWRCTV & 36.71 & 0.9240 & 13.53 & 5.01 & 29.58 & 0.6375 & 28.57 & 14.46 & 30.96 & 0.7174 & 29.07 & 15.31 \\
HIR-Diff + PLRDiff & 33.48 & 0.7606 & 42.15 & 8.77 & 27.52 & 0.5859 & 338.12 & 17.65 & 23.06 & 0.3942 & 467.35 & 31.89 \\
HIR-Diff + SwinIR & 36.23 & 0.8612 & 13.07 & 3.88 & 31.00 & 0.6963 & 21.15 & 7.59 & 30.03 & 0.6716 & 24.05 & 9.53 \\
HIR-Diff + R-PNN & 37.90 & 0.9390 & 11.52 & 4.12 & 34.82 & 0.9157 & 15.97 & 6.08 & 33.25 & 0.9048 & 18.57 & 8.04 \\
PWRCTV + PLRDiff & 38.52 & 0.9116 & 11.28 & 3.88 & 35.46 & 0.8691 & 30.24 & 5.97 & 34.41 & 0.8217 & 23.09 & 8.84 \\
PWRCTV + SwinIR & 37.50 & 0.9080 & 11.33 & 3.10 & 34.54 & 0.8638 & 15.96 & 5.12 & 34.60 & 0.8602 & 16.66 & 5.76 \\
UHiPandas & \underline{40.54} & \underline{0.9543} & \underline{8.52} & \underline{3.04} & \underline{36.82} & \underline{0.9261} & \underline{12.34} & \underline{4.66} & \underline{37.35} & \underline{0.9300} & \underline{11.74} & \underline{4.46} \\
\cmidrule(lr){1-13}
\textbf{Ours} & \textbf{41.52} & \textbf{0.9591} & \textbf{7.19} & \textbf{2.71} & \textbf{38.28} & \textbf{0.9404} & \textbf{10.94} & \textbf{4.05} & \textbf{38.66} & \textbf{0.9431} & \textbf{10.39} & \textbf{3.85} \\
\midrule
 & \multicolumn{4}{c}{Mixture (Case 1)} & \multicolumn{4}{c}{Mixture (Case 2)} & \multicolumn{4}{c}{Mixture (Case 3)} \\
\cmidrule(lr){2-5}\cmidrule(lr){6-9}\cmidrule(lr){10-13}
Methods & PSNR $\uparrow$ & SSIM $\uparrow$ & ERGAS $\downarrow$ & SAM $\downarrow$ & PSNR $\uparrow$ & SSIM $\uparrow$ & ERGAS $\downarrow$ & SAM $\downarrow$ & PSNR $\uparrow$ & SSIM $\uparrow$ & ERGAS $\downarrow$ & SAM $\downarrow$ \\
\midrule
PLRDiff + HIR-Diff & 30.90 & 0.7649 & 26.04 & 12.30 & 30.70 & 0.7687 & 35.69 & 13.35 & 31.63 & 0.7997 & 34.60 & 11.03 \\
PLRDiff + PWRCTV & 32.58 & 0.9079 & 23.82 & 11.79 & 32.13 & 0.9000 & 34.07 & 12.92 & 32.82 & 0.9059 & \underline{33.24} & 10.94 \\
SwinIR + HIR-Diff & 27.88 & 0.5443 & 34.58 & 12.53 & 27.62 & 0.5328 & 43.14 & 13.47 & 28.20 & 0.5456 & 42.82 & 11.84 \\
SwinIR + PWRCTV & 25.43 & 0.5544 & 393.81 & 27.50 & 23.98 & 0.4886 & 662.34 & 29.39 & 22.44 & 0.4233 & 685.00 & 30.17 \\
R-PNN + HIR-Diff & 30.52 & 0.7378 & 25.12 & 10.72 & 29.48 & 0.7004 & 34.86 & 12.24 & 29.48 & 0.7036 & 34.20 & 11.36 \\
R-PNN + PWRCTV & 32.45 & 0.7877 & 26.32 & 13.26 & 30.43 & 0.7176 & 73.68 & 16.23 & 29.56 & 0.6762 & 67.29 & 15.72 \\
HIR-Diff + PLRDiff & 24.58 & 0.4578 & 196.77 & 28.15 & 23.94 & 0.4272 & 80.01 & 28.41 & 25.74 & 0.5280 & 338.78 & 22.85 \\
HIR-Diff + SwinIR & 30.13 & 0.6949 & 26.73 & 10.51 & 29.64 & 0.6803 & 37.69 & 11.85 & 29.51 & 0.6577 & 38.12 & 11.62 \\
HIR-Diff + R-PNN & 33.04 & 0.9030 & 21.81 & 9.29 & 32.67 & 0.8946 & \underline{33.86} & 10.52 & 33.64 & 0.9007 & 33.35 & 9.44 \\
PWRCTV + PLRDiff & 35.00 & 0.8303 & 24.35 & 9.02 & 32.02 & 0.7559 & 234.17 & 15.44 & 31.27 & 0.7379 & 202.54 & 16.33 \\
PWRCTV + SwinIR & 35.65 & 0.8813 & 17.46 & 5.98 & 33.14 & 0.8249 & 219.03 & 11.64 & 32.60 & 0.8146 & 244.81 & 12.07 \\
UHiPandas & \underline{38.65} & \underline{0.9440} & \underline{10.78} & \underline{3.92} & \underline{36.49} & \underline{0.9223} & 43.82 & \underline{8.67} & \underline{36.37} & \underline{0.9218} & 44.13 & \underline{8.70} \\
\cmidrule(lr){1-13}
\textbf{Ours} & \textbf{39.52} & \textbf{0.9469} & \textbf{9.17} & \textbf{3.58} & \textbf{38.34} & \textbf{0.9434} & \textbf{10.66} & \textbf{4.14} & \textbf{36.44} & \textbf{0.9296} & \textbf{14.90} & \textbf{6.30} \\
\bottomrule
\end{tabular*}
\end{table*}

\begin{table*}[t]
\centering
\caption{Quantitative results on Qingpu and Xiong'an (best in bold, second best underlined).}
\label{tab:exp-hsi-mixed}
\label{tab:hsi-dataset-rows}
\footnotesize
\setlength{\tabcolsep}{1.8pt}
\renewcommand{\arraystretch}{0.98}
\setlength{\aboverulesep}{1pt}
\setlength{\belowrulesep}{1.5pt}
\setlength{\cmidrulesep}{1pt}
\begin{tabular*}{\textwidth}{@{\extracolsep{\fill}}*{14}{c}@{}}
\toprule
 & & \multicolumn{4}{c}{Mixture (Case 1)} & \multicolumn{4}{c}{Mixture (Case 2)} & \multicolumn{4}{c}{Mixture (Case 3)} \\
\cmidrule(lr){3-6}\cmidrule(lr){7-10}\cmidrule(lr){11-14}
Dataset & Methods & PSNR $\uparrow$ & SSIM $\uparrow$ & ERGAS $\downarrow$ & SAM $\downarrow$ & PSNR $\uparrow$ & SSIM $\uparrow$ & ERGAS $\downarrow$ & SAM $\downarrow$ & PSNR $\uparrow$ & SSIM $\uparrow$ & ERGAS $\downarrow$ & SAM $\downarrow$ \\
\midrule
\multirow{8}{*}{\rotatebox[origin=c]{90}{Qingpu}} & BM4D & 22.54 & 0.3971 & 91.66 & 23.26 & 25.36 & 0.5140 & 61.07 & 15.60 & 25.77 & 0.5388 & 53.29 & 13.63 \\
 & HLRTF & \underline{40.17} & 0.9392 & \underline{4.87} & \underline{1.74} & 33.76 & 0.7798 & 9.24 & 3.14 & 29.01 & 0.5498 & 17.83 & 5.57 \\
 & RCTV & 36.83 & 0.9183 & 11.74 & 3.88 & 33.64 & 0.8730 & 16.32 & 5.51 & 31.55 & 0.8311 & 20.32 & 7.07 \\
 & DDS2M & 29.88 & 0.8430 & 53.63 & 13.20 & 29.78 & 0.8552 & 53.49 & 13.12 & 29.70 & 0.8625 & 53.41 & 13.05 \\
 & LRTFR & 37.79 & 0.9200 & 5.74 & 1.85 & \underline{36.21} & 0.8951 & \underline{6.87} & \underline{2.92} & \underline{35.08} & 0.8770 & \underline{7.85} & \underline{2.60} \\
 & HIR-Diff & 29.17 & 0.8363 & 55.69 & 13.20 & 29.09 & 0.8295 & 55.69 & 13.21 & 28.91 & 0.8123 & 55.40 & 13.19 \\
 & CF-INR & 38.71 & \underline{0.9596} & 5.95 & 1.82 & 35.53 & \textbf{0.9335} & 8.56 & \textbf{2.62} & 33.35 & \underline{0.9086} & 10.99 & 3.42 \\
\cmidrule(lr){2-14}
 & \textbf{Ours} & \textbf{40.52} & \textbf{0.9681} & \textbf{3.95} & \textbf{1.45} & \textbf{37.04} & \underline{0.9309} & \textbf{6.36} & \textbf{2.62} & \textbf{37.09} & \textbf{0.9284} & \textbf{5.93} & \textbf{2.23} \\
\midrule
\multirow{8}{*}{\rotatebox[origin=c]{90}{Xiong'an}} & BM4D & 22.38 & 0.3987 & 43.57 & 18.29 & 24.96 & 0.5014 & 28.99 & 12.33 & 25.21 & 0.5095 & 25.93 & 10.85 \\
 & HLRTF & \underline{38.74} & \underline{0.9358} & \underline{4.45} & \underline{1.74} & \underline{33.70} & 0.8198 & \underline{6.99} & \underline{2.68} & 29.44 & 0.6351 & 11.62 & 4.48 \\
 & RCTV & 34.86 & 0.8863 & 9.16 & 3.77 & 31.92 & 0.8267 & 12.47 & 5.28 & 30.00 & 0.7754 & 15.83 & 6.75 \\
 & DDS2M & 29.05 & 0.8231 & 26.26 & 10.05 & 28.93 & 0.8250 & 26.17 & 9.92 & 28.81 & 0.8212 & 26.11 & 9.81 \\
 & LRTFR & 34.63 & 0.8213 & 6.18 & 2.01 & 33.32 & 0.7708 & 7.25 & 2.84 & 31.48 & 0.7421 & \underline{8.02} & \underline{2.66} \\
 & HIR-Diff & 28.47 & 0.8351 & 27.49 & 9.83 & 28.41 & 0.8277 & 27.41 & 9.82 & 28.29 & 0.8129 & 27.21 & 9.80 \\
 & CF-INR & 36.43 & 0.9285 & 5.14 & 2.14 & 33.65 & \underline{0.8762} & 7.30 & 2.95 & \underline{31.82} & \underline{0.8362} & 9.39 & 3.76 \\
\cmidrule(lr){2-14}
 & \textbf{Ours} & \textbf{38.76} & \textbf{0.9600} & \textbf{3.74} & \textbf{1.52} & \textbf{36.45} & \textbf{0.9140} & \textbf{4.91} & \textbf{2.17} & \textbf{34.62} & \textbf{0.8861} & \textbf{6.10} & \textbf{2.57} \\
\bottomrule
\end{tabular*}
\end{table*}

\subsection{Experimental Setup}
\label{sec:experimental_setup}

We evaluate our method on PAN-guided joint denoising and super-resolution (HiPandas)~\cite{hipandas} and unguided HSI denoising.
Both tasks use the same lightweight conditional U-Net architecture with bounded correction outputs, as described in Section~\ref{sec:method_feedback_analysis}.
Network training uses degraded observations and intermediate ADMM states.
We assess reconstruction quality using PSNR, SSIM, ERGAS, and SAM.
Higher PSNR and SSIM and lower ERGAS and SAM indicate better performance.

\subsection{PAN-Guided Joint Restoration}
\label{sec:pan_results}

\begin{figure*}[t]
    \centering
    \includegraphics[width=\textwidth]{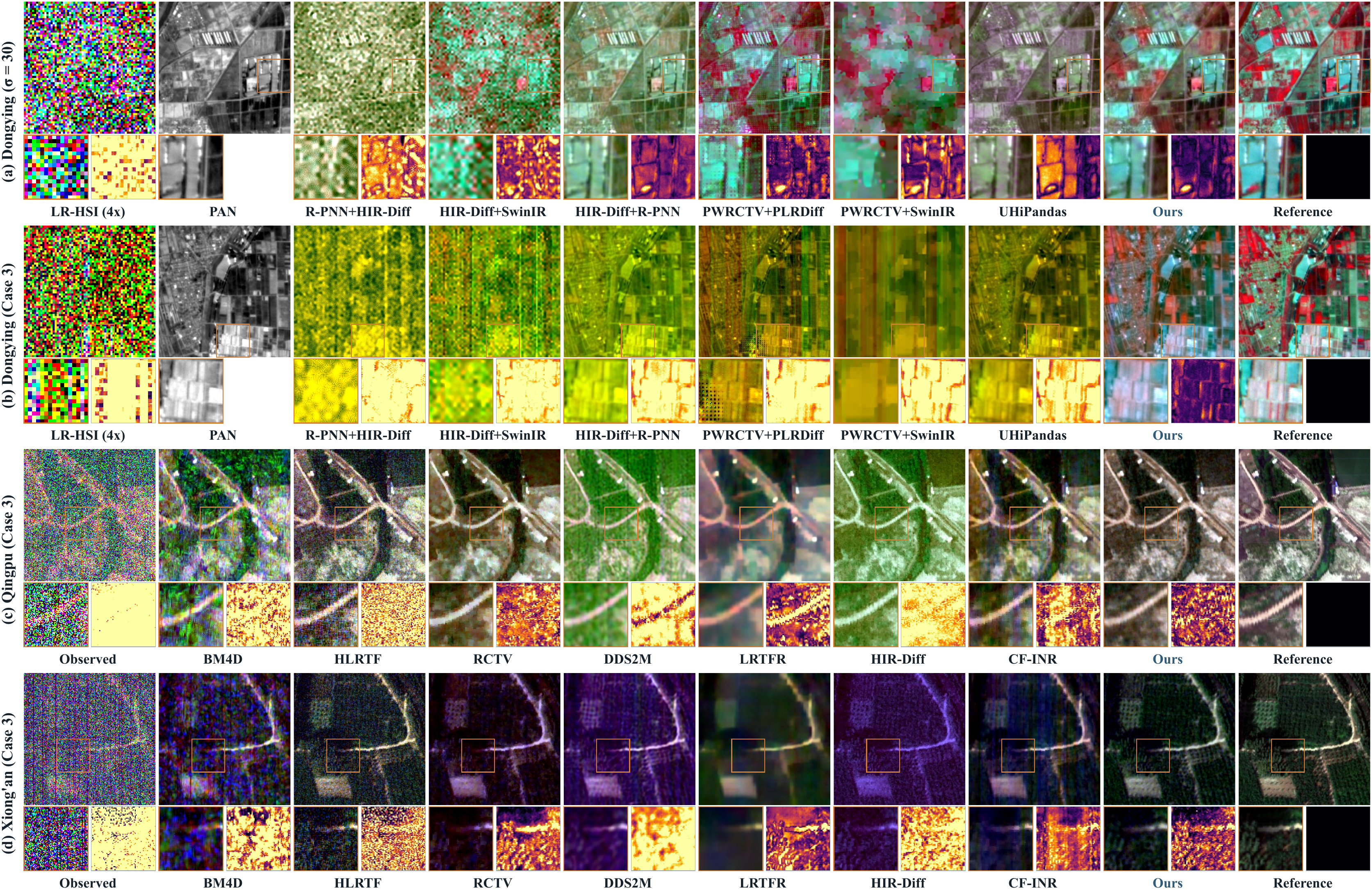}
    \caption{Qualitative comparisons of PAN-guided joint restoration and unguided HSI denoising.}
    \label{fig:qual_hipandas}
\end{figure*}

We evaluate $\times4$ joint restoration on the Dongying dataset~\cite{hipandas}, using 81 reference HSI patches of size $256\times256\times32$ and their corresponding PAN images.
We consider three Gaussian noise settings: i.i.d.\ noise with standard deviations of 10 and 30, and non-i.i.d.\ noise with bandwise standard deviations sampled uniformly from $[10,50]$.
We consider three mixed-noise settings, denoted as Cases 1--3, combining Gaussian noise, stripes, and dead lines across spectral bands.
Cases 1 and 2 use bandwise Gaussian standard deviations sampled uniformly from $[10,50]$, with fewer and more columns affected by stripes and dead lines, respectively.
Case 3 uses a fixed Gaussian standard deviation of 30 with the same structural corruption as Case 2.
We compare with cascaded combinations of HIR-Diff~\cite{hirdiff}, PWRCTV~\cite{pwrctv}, SwinIR~\cite{swinir}, PLRDiff~\cite{plrdiff}, and R-PNN~\cite{rpnn}.
HIR-Diff and PWRCTV perform denoising, while SwinIR performs super-resolution and PLRDiff and R-PNN perform pansharpening.
UHiPandas~\cite{hipandas} is also included as a method that directly performs joint restoration.
For the quantitative comparison, Table~\ref{tab:exp-hipandas} shows that our method outperforms the cascaded methods and UHiPandas under both Gaussian and mixed noise.
The improvements over cascaded methods and UHiPandas indicate better reconstruction accuracy and spectral consistency under both Gaussian and mixed noise.
For the qualitative comparison, Fig.~\ref{fig:qual_hipandas}(a,b) shows that our method preserves road and building structures, with colors more consistent with the reference.
Several cascaded methods exhibit residual noise, block artifacts, or color shifts, particularly under mixed noise.
Our reconstruction better preserves spatial details while reducing these distortions.

\subsection{Unguided HSI Denoising}
\label{sec:hsi_results}

We use the Qingpu and Xiong'an scenes, which contain 251 and 256 spectral bands, respectively, with 85 patches of size $256\times256$ per scene and noise setting.
We consider three mixed-noise settings, denoted as Cases 1--3, with bandwise Gaussian standard deviations sampled uniformly from $[10,50]$, $[30,70]$, and $[50,90]$, respectively.
All three cases also include stripes, dead lines, and salt-and-pepper noise in different groups of bands, using the same distributions for these additional noise components.
We compare with BM4D~\cite{bm4d}, HLRTF~\cite{hlrtf}, RCTV~\cite{rctv}, DDS2M~\cite{dds2m}, LRTFR~\cite{lrtfr}, HIR-Diff~\cite{hirdiff}, and CF-INR~\cite{cfinr}.
These methods cover restoration based on structural priors, test-time network fitting, and diffusion models.
For the quantitative comparison, Table~\ref{tab:exp-hsi-mixed} shows that our method achieves strong overall performance across both scenes and the three mixed-noise settings.
The results demonstrate improvements in reconstruction accuracy and spectral consistency over most competing methods.
For the qualitative comparison, Fig.~\ref{fig:qual_hipandas}(c,d) presents the reconstructions under Case 3.
Our method reduces visible noise while retaining road boundaries in Qingpu and repeated vegetation patterns in Xiong'an.
Several compared methods leave residual artifacts or blur these structures, whereas our reconstruction preserves their spatial organization more clearly.

\subsection{Ablation Studies}
\label{sec:ablation_analysis}

\paragraph{Effectiveness of training stages and bounded outputs.}
We compare five configurations:
(A): ADMM;
(B): the Coarse Correction Branch alone;
(C): two-branch residual correction without feedback adaptation;
(D): the complete method without output bounding;
and (E): the complete method.
Configuration D removes the scaled $\tanh$ mapping from both correction branches and repeats the three-stage training with the same settings.
Table~\ref{tab:ablation_stage_effectiveness} evaluates the contributions of the training stages and the effect of bounded correction outputs on Qingpu Case 3.

\begin{table}[!t]
\centering
\caption{Ablation results.}
\label{tab:ablation_stage_effectiveness}
\footnotesize
\setlength{\tabcolsep}{1pt}
\renewcommand{\arraystretch}{1.08}
\begin{tabular*}{\columnwidth}{@{\extracolsep{\fill}}*{9}{c}@{}}
\toprule
Variant & Crs. & Res. & FB & Bound & PSNR $\uparrow$ & SSIM $\uparrow$
& ERGAS $\downarrow$ & SAM $\downarrow$ \\
\midrule
(A) & $\times$ & $\times$ & $\times$ & -- & 27.56 & 0.4789 & 22.33 & 8.79 \\
(B) & $\checkmark$ & $\times$ & $\times$ & $\checkmark$ & 32.36 & 0.7215 & 12.23 & 4.77 \\
(C) & $\checkmark$ & $\checkmark$ & $\times$ & $\checkmark$ & 36.18 & 0.9190 & 6.56 & 2.34 \\
(D) & $\checkmark$ & $\checkmark$ & $\checkmark$ & $\times$ & 33.87 & 0.8931 & 10.36 & 4.85 \\
(E) & $\checkmark$ & $\checkmark$ & $\checkmark$ & $\checkmark$ & 37.09 & 0.9284 & 5.93 & 2.23 \\

\bottomrule
\end{tabular*}
\end{table}

\begin{figure}[t]
\centering
\includegraphics[width=\columnwidth]{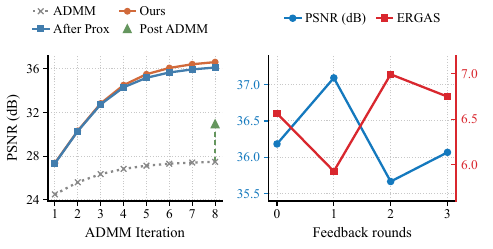}
\caption{Correction placement and feedback ablations.}
\label{fig:ablation_placement_feedback}
\vspace{-2mm}
\end{figure}

\paragraph{Effect of correction placement and feedback.}
We conduct ablation studies on correction placement within ADMM and the number of feedback adaptation rounds on Qingpu Case 3.
Fig.~\ref{fig:ablation_placement_feedback} (left) compares our correction before the proximal update (Ours) with two alternatives: correction after each proximal update (After Prox), and a single correction applied after ADMM terminates (Post ADMM).
For feedback, Fig.~\ref{fig:ablation_placement_feedback} (right) compares zero to three feedback adaptation rounds under the same total training budget for the residual branch.
A single round of feedback adaptation offers a favorable trade-off between reconstruction quality and the cost of generating new states.
Additional rounds incur extra cost without improving reconstruction quality in the evaluated settings.
Together, these comparisons support applying correction before the proximal update and using a single feedback adaptation.

\section{Conclusion}
\label{sec:conclusion}

We presented a self-supervised score-correction framework for hyperspectral image restoration that uses the statistics of intermediate ADMM states to correct proximal inputs while retaining the original structural regularization.
The Coarse Correction Branch provides a base correction, while the Residual Correction Branch learns the remaining correction and adapts through trajectory feedback.
Our analysis establishes sufficient conditions for bounded ADMM trajectory deviations and motivates bounded correction outputs.
Experiments on unguided hyperspectral denoising and panchromatic-guided joint restoration support the effectiveness of using solver-state statistics to improve model-based restoration.

\section*{LLM Usage Statement}
In this work, AI tools were used to assist with editing and refining author-produced manuscript text, code, and figures. They were not used to prepare related work or citations, design or conduct experiments, analyze results, create or annotate data, or develop research ideas, hypotheses, scientific claims, or conclusions. Neither the full manuscript nor major portions of it were provided to an LLM provider for reviewer-style feedback. All AI-assisted content was manually reviewed and checked by the authors, with revisions made as needed to ensure accuracy and consistency with the intended technical content. The authors take full responsibility for all submitted content.

{
  \small
  \bibliographystyle{ieeenat_fullname}
  \bibliography{bib/main}
}

\end{document}